\documentclass[10pt,twocolumn,letterpaper]{article}

\usepackage[pagenumbers]{cvpr}      

\usepackage{cuted} 

\usepackage{currfile} 

\usepackage{caption} 

\usepackage{tcolorbox}

\newcommand{\method}[0]{Video-CER}
\newcommand{\methodlong}[0]{\underline{Video} understanding with \underline{C}ounterfactual \underline{E}vidence \underline{R}ewards}

\newtcolorbox{promptbox}{
  colback=cyan!5,
  colframe=cyan!55!blue,
  boxrule=0.6pt,
  arc=2pt,
  left=6pt,
  right=6pt,
  top=5pt,
  bottom=5pt,
  before skip=6pt,
  after skip=6pt,
  width=\linewidth
}

\newtcolorbox{titledpromptbox}[1]{
  colback=black!2,
  colframe=black!30,
  colbacktitle=black!35,
  coltitle=white,
  fonttitle=\bfseries,
  fontupper=\ttfamily\footnotesize,
  title={#1},
  boxrule=0.6pt,
  arc=2pt,
  left=5pt,
  right=5pt,
  top=4pt,
  bottom=4pt,
  before skip=6pt,
  after skip=6pt
}

\definecolor{cvprblue}{rgb}{0.21,0.49,0.74}
\usepackage[pagebackref,breaklinks,colorlinks,allcolors=cvprblue]{hyperref}

\def\confName{CVPR}
\def\confYear{2027}

\title{Video-CER: Annotation-Free Grounded Video Understanding via \\ Counterfactual Evidence Rewards}

\author{Yeyao Tao$^{1}$ \quad Liaoyaqi Wang$^{2}$ \quad
Elias Stengel-Eskin$^{2}$ \quad Hong Xu$^{1}$\\
$^{1}$The Chinese University of Hong Kong\\
$^{2}$The University of Texas at Austin
}

\begin{document}
\maketitle
\begin{abstract}
Video question answering models often answer correctly without revealing \emph{where} in the video the answer is supported, making predictions hard to verify.
Temporal grounding tries to address this, but training it typically relies on temporal annotations that are expensive, noisy, and hard to scale.
We propose \method{} (\methodlong{}),
a reinforcement learning framework that learns grounding from question--answer labels alone. During Group Relative Policy Optimization (GRPO) training, the policy cites temporal segments alongside its answer, and a frozen evidence scorer evaluates them with two counterfactual rewards. The \emph{sufficiency} reward favors segments that alone support the answer, and the \emph{necessity} reward favors segments whose removal weakens support for the answer.
Across grounded VideoQA, temporal grounding, and general VideoQA benchmarks, \method{} improves localization without any temporal supervision: over the base model, grounded answer accuracy improves by 7.6 points on NExT-GQA and 7.2 points on ReXTime.
\end{abstract}

\section{Introduction}
\label{sec:intro}

Video question answering (VideoQA) is fundamental to real-world applications that require understanding events, including actions, interactions, and temporal relations~\citep{li2024MVBenchComprehensiveMultimodal,fu2025VideoMMEFirstEverComprehensive}.
However, answering correctly is not the same as answering for the right reasons~\citep{ying2022VisFISVisualFeature}.
A trustworthy VideoQA model should also indicate where in the video its answer is supported~\citep{xiao2024CanTrustYour, wan2026MultimodalFactLevelAttribution}.
For many questions the decisive piece of visual evidence appears in only a short temporal interval, while the rest of the video is irrelevant or weakly related~\citep{hu2026NeMoNeedleMontage}.
Most video-language models, however, return only a final answer or a free-form rationale, with no explicit link to the temporal evidence behind the prediction.
This makes their outputs hard to verify, and a correct answer may be driven by language priors, answer-option biases, or incidental visual cues instead of the relevant moment~\citep{xiao2024CanTrustYour,park2025AssessingModalityBias}.
\begin{figure}[t]
\centering
\includegraphics[width=\linewidth]{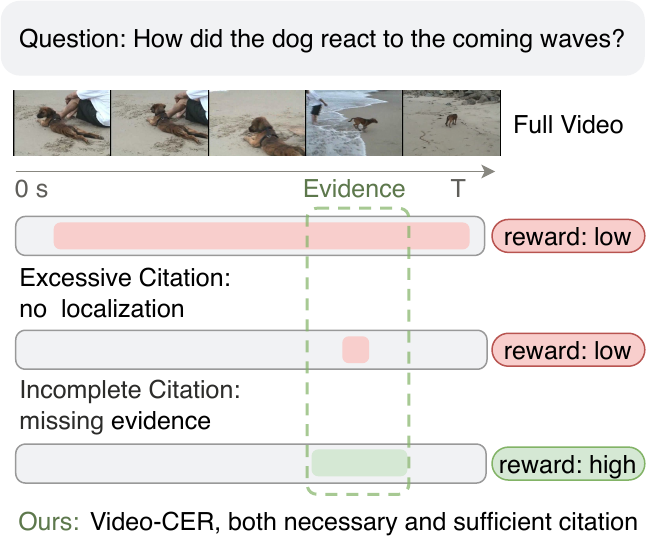}
\caption{\method{} uses counterfactual rewards to identify citations that are both necessary and sufficient. Overly long citations include irrelevant content, while overly short citations omit evidence needed to support the reasoning and final answer. Only citations aligned with the supporting evidence receive high scores, and \method{} learns this only through question–answer pairs.
}
\label{fig:teaser}
\end{figure}

\begin{figure*}[ht]
\centering
\includegraphics[width=\textwidth]{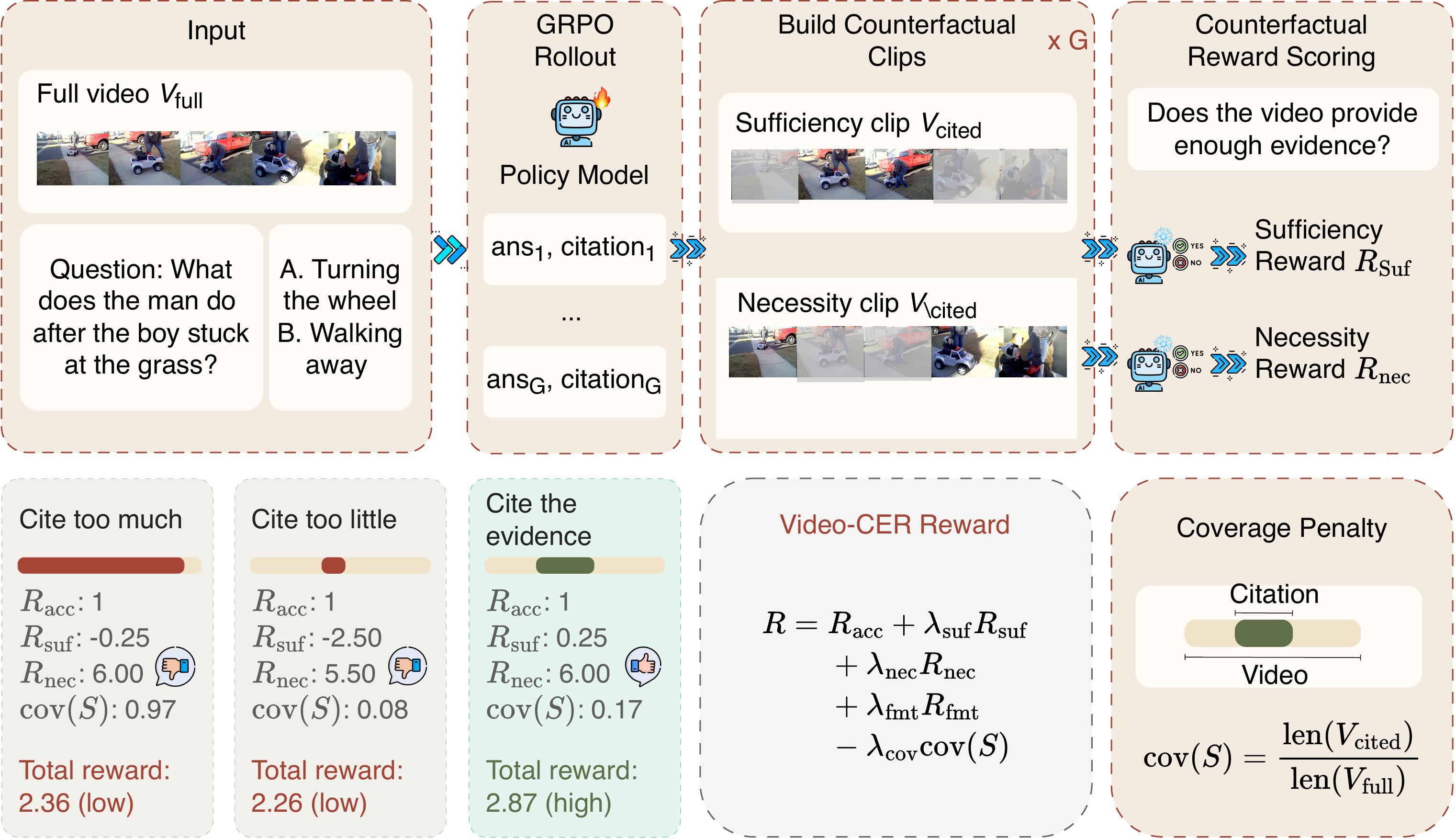}
\caption{\textbf{Overview of \method{}, our annotation-free temporal grounding framework. }The policy samples segment-grounded answers whose cited segments define counterfactual clips obtained by taking only cited segments (retained) or only the complement (removed).
The evidence scorer evaluates the sufficiency and necessity of these clips. These scores are combined with a format reward, a coverage penalty, and an accuracy reward to guide policy optimization toward accurate answers with precise video evidence. 
}
\label{fig:method-overview}
\end{figure*}

Temporal grounding addresses this limitation by requiring the model to identify the video segment that supports its answer, providing an explicit link between prediction and visual evidence.
Learning to perform temporal grounding typically requires temporal interval labels, which are expensive to obtain: annotators must inspect videos, decide precise start and end boundaries, and align those boundaries with language~\citep{wang2025GroundedVideoLLMSharpeningFinegrained,gupta2025TOGATemporallyGrounded}.
This annotation process is also difficult to standardize, since annotators may disagree about how much context to include around the evidence, producing noisy or loosely aligned boundaries~\citep{zhang2026TimeLensRethinkingVideo}.
These cost and quality issues make temporal labels hard to scale, and existing datasets often cover only a small portion of the events that appear in a video.
As a result, supervised temporal grounding remains tied to the coverage, reliability, and cost of human temporal annotations.

Intuitively, a segment is good evidence for an answer when it is both \textit{sufficient}---keeping only that segment still lets a model recover the answer---and \textit{necessary}---removing it makes the answer hard to recover.
We show the error types of excessive citation and incomplete evidence in Figure~\ref{fig:teaser}.
Building on this insight, we introduce \methodlong{}, or \textbf{\method{}}, an annotation-free reinforcement learning framework for temporally grounded video understanding.
Given a video and a question, the policy generates a response that interleaves reasoning with temporal segment citations and ends with a final answer; the cited segments are treated as the model's proposed evidence.
From these citations we construct two counterfactual clips: a \textit{cited-only} clip that retains the evidence and a \textit{residual clip} that removes it, and a fixed evidence scorer judges whether each clip still contains enough information to answer.
Figure~\ref{fig:method-overview} illustrates this counterfactual construction and the resulting policy update.
A sufficiency reward favors a cited-only clip that stays answerable; a necessity reward favors a residual clip that becomes unanswerable.
We use these rewards to optimize the policy with GRPO~\citep{shao2024DeepSeekMathPushingLimits}, inducing temporal grounding using only the question--answer label, with no ground-truth intervals.
The final reward provides grounding supervision without temporal labels and encourages citations that preserve answer-relevant evidence.

We use \method{} to train a \textit{Qwen3-VL-8B-Instruct}~\citep{bai2025Qwen3VLTechnicalReport} policy on NExT-QA~\citep{xiao2021NExTQANextPhase} question--answer labels alone and evaluate it on grounded VideoQA, temporal grounding, and general VideoQA benchmarks.
We find that: (1) Annotation-free grounding works.
Across all grounding benchmarks, the counterfactual evidence rewards improve localization with no temporal interval labels during training, raising mIoU from 23.6 to 31.5 on NExT-GQA~\citep{xiao2024CanTrustYour} and from 32.1 to 39.0 on ReXTime~\citep{chen2024ReXTimeBenchmarkSuite}, well beyond the scores achieved by reinforcement learning on answer correctness alone (24.3 and 31.6, respectively).
(2) Grounding and QA improve together, with no trade-off.
Grounded answer accuracy rises by 7.6 points on NExT-GQA and 7.2 points on ReXTime, and general VideoQA is preserved rather than sacrificed, with MVBench~\citep{li2024MVBenchComprehensiveMultimodal} improving from 61.1 to 62.1.
(3) \method{} learns the general temporal grounding capability rather than dataset-specific cues.
Although trained on NExT-QA, it consistently improves the localization performance on ReXTime, ActivityNet-TVG~\citep{krishna2017DenseCaptioningEventsVideos}, and Charades-STA~\citep{gao2017TALLTemporalActivity}.

Our human preference study further shows that the localization gains correspond to improvements in the quality of the model's temporal citations and explanations.
We run a blind human preference study restricted to questions that all models answer correctly to judge the cited timestamps and the explanation.
Across 150 rankings from three annotators on 50 questions, annotators prefer \method{} over the base policy in 70.7\% of judgments and disprefer it in 17.3\%, with 12.0\% tied.

\section{Related work}
\label{sec:related}

\paragraph{Grounded video understanding.}
Recent video large multimodal models have improved open-ended video conversation and question answering, but correct answers alone do not establish whether a model has identified the visual evidence supporting its predictions~\citep{li2024LLaVAOneVisionEasyVisual,zhang2023VideoLLaMAInstructiontunedAudioVisual,zhang2025LLaVAVideoVideoInstruction,xiao2024CanTrustYour}.
Grounded VideoQA benchmarks such as NExT-GQA and ReXTime evaluate both answer quality and the localization of supporting evidence~\citep{xiao2024CanTrustYour,chen2024ReXTimeBenchmarkSuite}, while broader multimodal attribution work examines the evidence underlying reasoning outputs~\citep{wan2026MultimodalFactLevelAttribution}.
Earlier works such as TimeChat~\citep{ren2024TimeChatTimesensitiveMultimodal}, VTG-LLM~\citep{guo2025VTGLLMIntegratingTimestamp}, LITA~\citep{huang2025LITALanguageInstructed}, and VTimeLLM~\citep{huang2024VTimeLLMEmpowerLLM} develop temporal grounding methods that localize the interval corresponding to a language query.
However, these are all supervised approaches that learn from annotated temporal intervals, whose collection is labor-intensive and time-consuming~\citep{wang2025GroundedVideoLLMSharpeningFinegrained,gupta2025TOGATemporallyGrounded}.
Our work pursues a weakly supervised approach that uses the model's own temporal citations to construct evidence-based training signals, without relying on costly annotated temporal intervals.

\paragraph{Reinforcement learning for multimodal video understanding.}
Reinforcement learning has become an effective post-training approach for improving multimodal reasoning, with recent work adapting reward design to the temporal structure of video.
Video-R1 encourages models to use temporal information when answering questions~\citep{feng2026VideoR1ReinforcingVideo}, while VideoRFT introduces a semantic-consistency reward to align reasoning with visual evidence~\citep{wang2025VideoRFTIncentivizingVideo}.
VideoChat-R1 and Reinforcement Learning Tuning for VideoLLMs extend reinforcement tuning to spatio-temporal perception and temporal grounding~\citep{li2025VideoChatR1EnhancingSpatioTemporal,li2025ReinforcementLearningTuning}, and Zoom-Zero combines video understanding with temporal zoom-in~\citep{shen2025ZoomZeroReinforcedCoarsetoFine}.
These works connect video reasoning and localization through reward-based optimization.
However, when grounding rewards are computed against annotated intervals, reinforcement learning retains the need for temporal supervision.
We therefore introduce counterfactual evidence rewards that evaluate whether cited segments are sufficient when retained and necessary when removed, providing temporal grounding supervision without ground-truth interval labels.

\section{Preliminaries}
\label{sec:preliminaries}

We first examine whether counterfactual answerability judgments provide a signal for temporal grounding.
Counterfactual interventions by retaining or removing relevant inputs have been explored in other settings~\citep{chuang2025SelfCiteSelfSupervisedAlignment,hase2026CounterfactualSimulationTraining,wan2025ContrastiveRegionGuidance}.
We test whether a multimodal large language model distinguishes annotated evidence from random segments before using its judgments to train a grounding policy.

\paragraph{Evidence scorer.}
\label{subsec:evidence-scorer}
Let $V_{\mathrm{full}}$ denote the full video, $Q$ the question, and $A_{1{:}K}$ its $K$ answer options.
We use \textit{Qwen3-VL-8B-Instruct}~\citep{bai2025Qwen3VLTechnicalReport} as the evidence scorer $f_\phi$, which judges whether a clip $V$ contains enough visual evidence to determine the correct answer.
The scorer receives the clip $V$, question $Q$, and answer options $A_{1{:}K}$.
It is prompted to judge whether the clip contains enough visual evidence to determine the correct answer:
\begin{promptbox}
\texttt{<video>}\\
\textbf{Question:} $Q$\\
\textbf{Options:} $A_1, A_2,...,A_K$\\
Does the video provide enough evidence to determine the correct answer to the question?
Answer Yes or No.
\end{promptbox}
Motivated by works on confidence estimation~\citep{tian2023JustAskCalibration,wang2026AlwaysTellMe}, we define an answerability score as the log-odds of the scorer's ``Yes'' versus ``No'' response:
\begin{equation}
\label{eq:scorer-log-odds}
\mathrm{logit}(V) =
\log
\frac{
P_\phi(\mathrm{Yes}\mid Q,A_{1{:}K},V)
}{
P_\phi(\mathrm{No}\mid Q,A_{1{:}K},V)
}.
\end{equation}
Higher scores indicate stronger judged answerability.
\begin{table}[ht]
\centering
\caption{Offline reward validation on NExT-GQA. Positive gaps indicate that ground-truth evidence supports answerability more strongly than random segments of equal duration. \%$>$0 reports the percentage of positive gaps; $d$ denotes Cohen's effect size.}
\label{tab:reward-validation}
\small
\begin{tabular}{lrrrrr}
\hline
Reward & $\Delta_{\mathrm{gt}}$ & $\Delta_{\mathrm{rand}}$ & gap & \%$>$0 & $d$ \\
\specialrule{\arrayrulewidth}{0pt}{2pt}
Sufficiency & +2.16 & +4.59 & +2.43 & 72.2 & +0.63 \\
Necessity & +1.13 & +0.16 & +0.97 & 62.8 & +0.46 \\
\hline
\end{tabular}
\end{table}

\paragraph{Offline reward validation.}
We verify on the full NExT-GQA test split that the evidence scorer responds to ground-truth evidence under both counterfactuals, using the log-odds (logit) of the answerability judgment.
For a ground-truth evidence segment, $V_{\mathrm{gt}}$ denotes the clip retaining only that segment, and $V_{\setminus\mathrm{gt}}$ denotes the residual video after removing it.
Similarly, $V_{\mathrm{rand}}$ retains only a random segment of the same duration, and $V_{\setminus\mathrm{rand}}$ removes that random segment from the full video.
For sufficiency, we compare keeping only the ground-truth segment against keeping only a random segment of the same duration:
\begin{subequations}\label{eq:sufficiency-diagnostic}
\begin{gather}
\Delta^{\mathrm{suf}}_{\mathrm{gt}}
  = \mathrm{logit}(V_{\mathrm{full}}) - \mathrm{logit}(V_{\mathrm{gt}}), \label{eq:sufficiency-gt-drop}\\
\Delta^{\mathrm{suf}}_{\mathrm{rand}}
  = \mathrm{logit}(V_{\mathrm{full}}) - \mathrm{logit}(V_{\mathrm{rand}}), \label{eq:sufficiency-random-drop}\\
\mathrm{gap}^{\mathrm{suf}}
  = \Delta^{\mathrm{suf}}_{\mathrm{rand}} - \Delta^{\mathrm{suf}}_{\mathrm{gt}}. \label{eq:sufficiency-gap}
\end{gather}
\end{subequations}
For necessity, we compare removing the ground-truth segment against removing a random, non-overlapping segment of the same total duration:
\begin{subequations}\label{eq:necessity-diagnostic}
\begin{gather}
\Delta^{\mathrm{nec}}_{\mathrm{gt}}
  = \mathrm{logit}(V_{\mathrm{full}}) - \mathrm{logit}(V_{\setminus\mathrm{gt}}), \label{eq:necessity-gt-drop}\\
\Delta^{\mathrm{nec}}_{\mathrm{rand}}
  = \mathrm{logit}(V_{\mathrm{full}}) - \mathrm{logit}(V_{\setminus\mathrm{rand}}), \label{eq:necessity-random-drop}\\
\mathrm{gap}^{\mathrm{nec}}
  = \Delta^{\mathrm{nec}}_{\mathrm{gt}} - \Delta^{\mathrm{nec}}_{\mathrm{rand}}. \label{eq:necessity-gap}
\end{gather}
\end{subequations}
A positive gap means the ground-truth evidence behaves differently from a random clip, so the corresponding reward carries a grounding signal.
Table~\ref{tab:reward-validation} shows both gaps are clearly positive: keeping only the ground-truth segment preserves answerability better than keeping a random span ($\mathrm{gap}^{\mathrm{suf}}=+2.43$, Cohen's $d=0.63$), and removing the ground-truth segment hurts answerability more than removing a random span ($\mathrm{gap}^{\mathrm{nec}}=+0.97$, $d=0.46$).
The gap is positive on 72.2\% of sufficiency samples and 62.8\% of necessity samples, and both gaps are significant at $p<10^{-200}$ (one-sided Wilcoxon).

Beyond the comparison with random segments, we test whether the combined sufficiency and necessity reward favors citations that retain more of the annotated event.
At fixed duration, shifting a citation farther from the event progressively lowers the mean reward, as does trimming more footage from the annotated interval.
Expanding the interval raises the mean reward, because with a wider citation, the clip used for sufficiency still contains the same annotated evidence, and removing the wider interval still leaves that evidence out of the clip used for necessity.
This motivates a reward design that penalizes overly long citations.
The supplementary material reports the full results for shifting, trimming, and expanding the annotated intervals.

These results motivate applying the same scorer to policy-generated temporal citations, whose boundaries are not supervised during training.

\section{\method{}}
\label{sec:method}

Building on the evidence signal examined in Section~\ref{sec:preliminaries}, \method{} trains a policy to generate an answer and supporting temporal citations using only question--answer supervision.
For each video $V_{\mathrm{full}}$, question $Q$, and answer options $A_{1{:}K}$, the only training label is the correct answer $y$.
Figure~\ref{fig:method-overview} summarizes the training pipeline.

\subsection{Constructing evidence clips from citations}
\label{subsec:evidence-clip-construction}

Each policy rollout terminates with a final answer letter $o$ and cites temporal segments in the video.
Unlike the ground-truth segments used in the preliminary diagnostic, these citations are generated by the policy without temporal labels.
We write the cited segment set as
\begin{equation}
\label{eq:cited-segments}
S=\{[t_{\mathrm{start}}^{(i)},t_{\mathrm{end}}^{(i)}]\}_{i}.
\end{equation}
For each segment, $0 \leq t_{\mathrm{start}}^{(i)} < t_{\mathrm{end}}^{(i)} \leq T$, where $T$ is the duration of $V_{\mathrm{full}}$.
Let $U(S)=\bigcup_i [t_{\mathrm{start}}^{(i)},t_{\mathrm{end}}^{(i)}]$ denote the union of cited intervals, which merges any overlaps.
Applying the retain/remove operations from Section~\ref{sec:preliminaries} to policy-generated citations instead of ground-truth evidence, we construct two clips from this union:
\begin{equation}
\label{eq:counterfactual-clips}
\begin{aligned}
V_{\mathrm{cited}} &= V_{\mathrm{full}}[U(S)], \\
V_{\setminus\mathrm{cited}} &= V_{\mathrm{full}}[[0,T]\setminus U(S)]
\end{aligned}
\end{equation}
where $V_{\mathrm{cited}}$ retains only the proposed evidence; $V_{\setminus\mathrm{cited}}$ is the residual after removing it.

\subsection{Counterfactual evidence rewards}
\label{subsec:evidence-reward}
We evaluate the retained and residual videos with the scorer defined in Section~\ref{sec:preliminaries}.
The scorer is a frozen copy of the initial policy and remains fixed while the policy is updated.
Because the log-odds score $\mathrm{logit}(V)$ is unbounded, we bound the reward magnitude by truncating each score to $[-c,c]$:
\begin{equation}
\label{eq:score-clipping}
\mathrm{clip}(x,-c,c)=\max\bigl(-c,\min(c,x)\bigr),
\end{equation}
where $c>0$ is the clipping threshold.
See the supplementary material for hyperparameter settings.
The \textbf{sufficiency} reward favors citations for which the scorer assigns a high answerability score to the cited-only clip.
\begin{equation}
\label{eq:sufficiency-reward}
R_{\mathrm{suf}}(S) =
\mathrm{clip}(\mathrm{logit}(V_{\mathrm{cited}}), -c, +c).
\end{equation}

The \textbf{necessity} reward favors citations whose removal lowers the answerability score relative to the full video.
To implement this, we contrast the full video with the residual video:
\begin{equation}
\label{eq:necessity-contrast}
\begin{aligned}
\widetilde{R}_{\mathrm{nec}}(S) =
&\mathrm{clip}(\mathrm{logit}(V_{\mathrm{full}}), -c, +c)\\
&-
\mathrm{clip}(\mathrm{logit}(V_{\setminus\mathrm{cited}}), -c, +c).
\end{aligned}
\end{equation}
For a fixed prompt, the clipped full-video log-odds term is identical for every rollout in the same GRPO group~\citep{shao2024DeepSeekMathPushingLimits}.
It is therefore removed by group-relative normalization.
We use the rollout-dependent equivalent
\begin{equation}
\label{eq:necessity-reward}
R_{\mathrm{nec}}(S) =
-
\mathrm{clip}(\mathrm{logit}(V_{\setminus\mathrm{cited}}), -c, +c),
\end{equation}
which saves a scorer forward pass over the full video.

\subsection{Coverage penalty}
An overly broad citation can satisfy both answerability criteria: the retained video contains the supporting evidence, and removing the citation leaves the residual without it, even if the citation also includes irrelevant content.
On NExT-GQA, expanding the annotated interval to twice its duration (temporal IoU $0.5$) raises the mean evidence reward by $0.255$ relative to the original interval.
See Table~\ref{tab:supp-boundary-sensitivity} in the supplementary material for more details.
To balance evidence coverage and segment compactness~\citep{kim2026FindingOptimalVideo}, we penalize unnecessary coverage with
\begin{equation}
\label{eq:coverage-penalty}
\mathrm{cov}(S) =
\frac{\left|\bigcup_i [t_{\mathrm{start}}^{(i)},t_{\mathrm{end}}^{(i)}]\right|}{|V_{\mathrm{full}}|},
\end{equation}
where the numerator is the duration of the merged citation union.
This penalty favors compact evidence, while the sufficiency and necessity rewards encourage that the model retains answer-supporting information.

\subsection{Training objective and optimization}
The complete reward for a sampled response is
\begin{equation}
\label{eq:full-reward}
\begin{aligned}
R =
&R_{\mathrm{acc}}
+
\lambda_{\mathrm{suf}}R_{\mathrm{suf}}
+
\lambda_{\mathrm{nec}}R_{\mathrm{nec}} \\
&+
\lambda_{\mathrm{fmt}}R_{\mathrm{fmt}}
-
\lambda_{\mathrm{cov}}\mathrm{cov}(S).
\end{aligned}
\end{equation}
The nonnegative weights $\lambda_{\mathrm{suf}}$, $\lambda_{\mathrm{nec}}$, $\lambda_{\mathrm{fmt}}$, and $\lambda_{\mathrm{cov}}$ control the contribution of each term.
The accuracy reward is $R_{\mathrm{acc}}=\mathbf{1}[o=y]$.
The format reward $R_{\mathrm{fmt}}$ is a bonus for producing a parseable segment-grounded response with valid temporal intervals and a final answer.
The answer reward preserves task correctness, while the sufficiency and necessity rewards provide temporal grounding supervision without labeled temporal intervals.
See the supplementary material for further details.

We use this compound reward to train the policy with GRPO~\citep{shao2024DeepSeekMathPushingLimits}.
For each prompt, the behavior policy samples a group of rollouts, computes the reward above for each rollout, and updates the policy using group-relative advantages.
The only human-provided supervision is the question--answer label used by $R_{\mathrm{acc}}$; all temporal grounding supervision is induced from the policy's own citations and the scorer's evidence judgments.

\section{Experiments}
\label{sec:experiments}

\subsection{Setup}
\label{subsec:experiment-setup}

\paragraph{Training datasets.}
We train on NExT-QA~\citep{xiao2021NExTQANextPhase}, a video question answering dataset with multiple-choice questions over untrimmed videos.
For each example, the policy receives the video, question, and answer options, while the reward uses only the ground-truth answer label.
We filter NExT-QA training samples using rollouts from the base model.
We exclude questions that the model consistently answers incorrectly.
Among questions it consistently answers correctly, we retain those with greater variability in the cited temporal segments.
After preprocessing, we obtain 16K training examples and train for 1000 steps.
We conduct GRPO directly on this QA-labeled corpus, without temporal annotations.

\paragraph{Evaluation suites.}
We evaluate across three task families.
(1) For \textbf{grounded video question answering}, where a model must both answer the question and localize the supporting temporal evidence, we use NExT-GQA~\citep{xiao2024CanTrustYour} and ReXTime~\citep{chen2024ReXTimeBenchmarkSuite}; on both we report answer accuracy alongside grounding metrics, as well as the joint grounded-QA metric that requires the answer to be correct and the predicted interval to be well localized.
(2) For \textbf{general video question answering}, we report multiple-choice accuracy on MVBench~\citep{li2024MVBenchComprehensiveMultimodal}, which spans a broad set of perception- and reasoning-oriented subtasks.
(3) For \textbf{temporal grounding}, where the model localizes the interval described by a language query, we report Recall@1 and mean IoU on ActivityNet-TVG~\citep{krishna2017DenseCaptioningEventsVideos} and Charades-STA~\citep{gao2017TALLTemporalActivity}.

\begin{table*}[!t]
\centering
\caption{\textbf{Grounded VideoQA results on NExT-GQA.} Acc@IoU$\geq$0.5 requires both a correct answer and IoU$\geq$0.5; Temporal-GT indicates temporal ground-truth supervision in the method's training pipeline. Best in \textbf{bold}, second best \underline{underlined}, with ties at displayed precision; -- denotes unreported results.}
\label{tab:nextgqa-grounded-qa}
\small
\setlength{\tabcolsep}{3pt}
\begin{tabular}{lcrrrrr}
\specialrule{\arrayrulewidth}{0pt}{4pt}
Model & Temporal-GT & mIoU & \shortstack{R@1\\(IoU$\geq$0.3)} & \shortstack{R@1\\(IoU$\geq$0.5)} & Acc & Acc@IoU$\geq$0.5 \\
\specialrule{\arrayrulewidth}{4pt}{2pt}
Qwen3-VL-8B-Instruct & & 23.6 & 30.7 & 16.5 & 70.0 & 12.6 \\
\specialrule{\arrayrulewidth}{3pt}{5pt}
CRA~\citep{chen2025CrossmodalCausalRelation} & No & 13.5 & 20.1 & 9.6 & 70.2 & -- \\
GroundFormer~\citep{seo2026WhatYouAsk} & No & 17.5 & 26.5 & 12.8 & 61.7 & -- \\
TOGA~\citep{gupta2025TOGATemporallyGrounded} & No & 24.4 & -- & 21.1 & 67.0 & -- \\
TimeChat~\citep{ren2024TimeChatTimesensitiveMultimodal} & Yes & 22.7 & 33.8 & 17.6 & 28.3 & 5.6 \\
VTimeLLM~\citep{huang2024VTimeLLMEmpowerLLM} & Yes & 19.4 & 29.1 & 14.5 & 45.7 & 6.8 \\
Grounded-VideoLLM~\citep{wang2025GroundedVideoLLMSharpeningFinegrained} & Yes & 20.5 & 28.2 & 16.4 & \underline{74.8} & 12.9 \\
VideoChat-TPO~\citep{yan2025TaskPreferenceOptimization} & Yes & 27.9 & 41.2 & 21.1 & \textbf{76.1} & 16.8 \\
\specialrule{\arrayrulewidth}{3pt}{5pt}
GRPO ($R_{\mathrm{acc}}$) & No & 24.3 & 32.2 & 17.8 & 74.7 & 14.3 \\
GRPO ($R_{\mathrm{acc}} + R_{\mathrm{nec}}$) & No & 29.5 & 42.0 & 24.2 & 73.9 & 19.4 \\
GRPO ($R_{\mathrm{acc}} + R_{\mathrm{suf}}$) & No & \underline{31.1} & \underline{43.9} & \underline{25.4} & 73.3 & \underline{19.9} \\
\method{} (Ours) & No & \textbf{31.5} & \textbf{44.1} & \textbf{25.6} & 73.3 & \textbf{20.2} \\
\hline
\end{tabular}
\end{table*}

\paragraph{Model and baselines.}
We compare against prior grounded VideoQA and temporal grounding methods.
Among methods trained without temporal annotations, CRA~\citep{chen2025CrossmodalCausalRelation} and GroundFormer~\citep{seo2026WhatYouAsk} infer evidence segments from attention over video frames, while TOGA~\citep{gupta2025TOGATemporallyGrounded} learns to generate segment boundaries from automatically captioned clips.
Among methods trained with temporal annotations, TimeChat~\citep{ren2024TimeChatTimesensitiveMultimodal}, VTimeLLM~\citep{huang2024VTimeLLMEmpowerLLM}, and Grounded-VideoLLM~\citep{wang2025GroundedVideoLLMSharpeningFinegrained} generate the start and end positions of the relevant segment, while VideoChat-TPO~\citep{yan2025TaskPreferenceOptimization} predicts those boundaries with a dedicated temporal grounding head.
On the two grounded-QA benchmarks, we evaluate prior models with publicly available checkpoints and supplement these comparisons with published results; on the two temporal grounding benchmarks, we use results reported in prior work.
The Temporal-GT column indicates each method's use of temporal supervision.
To isolate the contribution of our reward design, we also compare variants initialized from the same \textit{Qwen3-VL-8B-Instruct} checkpoint, using the same training data and prompts and differing only in their reward terms.
\textit{Qwen3-VL-8B-Instruct} is the untrained base policy, evaluated zero-shot with the same prompt as the trained variants, and measures what the backbone already does before any reinforcement learning.
In the tables, $R_{\mathrm{acc}}$, $R_{\mathrm{suf}}$, and $R_{\mathrm{nec}}$ denote the answer-correctness, sufficiency, and necessity rewards, respectively.
\emph{GRPO ($R_{\mathrm{acc}}$)} is trained with the answer-correctness reward $R_{\mathrm{acc}}$ alone, with no counterfactual evidence terms.
It isolates how much of the improvement comes from reinforcement learning on QA labels rather than from our counterfactual evidence rewards.
\emph{GRPO ($R_{\mathrm{acc}} + R_{\mathrm{suf}}$)} sets $\lambda_{\mathrm{nec}}{=}0$ and \emph{GRPO ($R_{\mathrm{acc}} + R_{\mathrm{nec}}$)} sets $\lambda_{\mathrm{suf}}{=}0$, so that each counterfactual signal can be assessed in isolation against \emph{\method{} (Ours)}, which uses the complete reward.
All other hyperparameters are fixed across variants.

\paragraph{Metrics.} 
All metrics are reported as percentages, and higher is better.
$\mathrm{Acc}$ is multiple-choice answer accuracy; the remaining metrics evaluate temporal grounding.
Let $P$ be the predicted temporal span and $G$ the annotated ground truth, with $|\cdot|$ denoting duration; for multi-segment responses we take the merged union $U(S)$ as $P$.
We report mean Intersection over Union (mIoU), averaging
\begin{equation}
\label{eq:iou}
\mathrm{IoU} = |P \cap G| / |P \cup G|,
\end{equation}
over the evaluation set.
IoU penalizes spans that are too narrow or too wide.
$\mathrm{R1@}\tau$ is the fraction of questions with $\mathrm{IoU} \ge \tau$.
We report $\tau \in \{0.3, 0.5\}$ because the mean alone cannot distinguish a model that is uniformly approximate from one that is precise on some questions and badly localized on others: $\tau = 0.3$ measures whether the model finds roughly the right region, while $\tau = 0.5$ requires substantial agreement with the annotated boundaries.
Because grounding metrics alone can reward a well-localized but incorrect answer, we also report $\mathrm{Acc@IoU}\!\ge\!0.5$ on both NExT-GQA and ReXTime, requiring both a correct answer and $\mathrm{IoU} \ge 0.5$.

\paragraph{Implementation details.}
For main results, we initialize the policy from \textit{Qwen3-VL-8B-Instruct}~\citep{bai2025Qwen3VLTechnicalReport} and train it with GRPO~\citep{shao2024DeepSeekMathPushingLimits}.
A frozen copy of the base model checkpoint serves as the evidence scorer.
Videos are sampled at 2 fps. 
More details can be found in the supplementary material.

\begin{table*}[t]
\centering
\caption{\textbf{Grounded VideoQA results on ReXTime.} Acc@IoU$\geq$0.5 requires both a correct answer and IoU$\geq$0.5; Temporal-GT indicates temporal ground-truth supervision in the method's training pipeline. Best in \textbf{bold}, second best \underline{underlined}, with ties at displayed precision; -- denotes unreported results.}
\label{tab:rextime}
\small
\setlength{\tabcolsep}{3pt}
\begin{tabular}{lcrrrrr}
\specialrule{\arrayrulewidth}{0pt}{4pt}
Model & Temporal-GT & mIoU & \shortstack{R@1\\(IoU$\geq$0.3)} & \shortstack{R@1\\(IoU$\geq$0.5)} & Acc & Acc@IoU$\geq$0.5 \\
\specialrule{\arrayrulewidth}{4pt}{2pt}
Qwen3-VL-8B-Instruct & & 32.1 & 41.3 & 30.4 & 74.1 & 24.8 \\
\specialrule{\arrayrulewidth}{3pt}{5pt}
TOGA~\citep{gupta2025TOGATemporallyGrounded} & No & 25.5 & 29.9 & 19.8 & -- & -- \\
TimeChat~\citep{ren2024TimeChatTimesensitiveMultimodal} & Yes & 15.9 & 20.7 & 10.7 & 45.8 & 4.2 \\
VTimeLLM~\citep{huang2024VTimeLLMEmpowerLLM} & Yes & 15.5 & 21.2 & 13.7 & 39.3 & 5.0 \\
Grounded-VideoLLM~\citep{wang2025GroundedVideoLLMSharpeningFinegrained} & Yes & 24.8 & 31.2 & 23.7 & 67.6 & 16.6 \\
VideoChat-TPO~\citep{yan2025TaskPreferenceOptimization} & Yes & 29.5 & 46.9 & 24.2 & 73.0 & 18.5 \\
\specialrule{\arrayrulewidth}{3pt}{5pt}
GRPO ($R_{\mathrm{acc}}$) & No & 31.6 & 40.6 & 30.3 & 74.4 & 25.0 \\
GRPO ($R_{\mathrm{acc}} + R_{\mathrm{nec}}$) & No & 35.6 & 46.4 & \underline{34.1} & 73.4 & 28.0 \\
GRPO ($R_{\mathrm{acc}} + R_{\mathrm{suf}}$) & No & \underline{36.4} & \underline{47.8} & 34.0 & \textbf{75.8} & \underline{29.0} \\
\method{} (Ours) & No & \textbf{39.0} & \textbf{50.4} & \textbf{38.0} & \underline{74.8} & \textbf{32.0} \\
\hline
\end{tabular}
\end{table*}

\begin{table*}[ht]
\centering
\caption{\textbf{Temporal grounding results on ActivityNet-TVG and Charades-STA.} Temporal-GT indicates temporal ground-truth supervision in the method's training pipeline. Best in \textbf{bold}, second best \underline{underlined}; -- denotes results not reported here.}
\label{tab:temporal-grounding}
\footnotesize
\setlength{\tabcolsep}{2pt}
\begin{tabular}{lcrrrrrrrr}
\specialrule{\arrayrulewidth}{0pt}{4pt}
& & \multicolumn{4}{c}{ActivityNet-TVG} & \multicolumn{4}{c}{Charades-STA} \\
\cmidrule(lr){3-6}\cmidrule(lr){7-10}
Model & Temporal-GT & mIoU & \shortstack{R@1\\(IoU$\geq$0.3)} & \shortstack{R@1\\(IoU$\geq$0.5)} & \shortstack{R@1\\(IoU$\geq$0.7)} & mIoU & \shortstack{R@1\\(IoU$\geq$0.3)} & \shortstack{R@1\\(IoU$\geq$0.5)} & \shortstack{R@1\\(IoU$\geq$0.7)} \\
\specialrule{\arrayrulewidth}{4pt}{2pt}
Qwen3-VL-8B-Instruct & & 31.4 & 42.5 & 28.7 & 17.3 & 41.8 & 67.5 & 39.8 & 16.5 \\
\specialrule{\arrayrulewidth}{3pt}{5pt}
VTimeLLM~\citep{huang2024VTimeLLMEmpowerLLM} & Yes & 30.4 & 44.0 & 27.8 & 14.3 & 31.2 & 51.0 & 27.5 & 11.4 \\
TimeChat~\citep{ren2024TimeChatTimesensitiveMultimodal} & Yes & -- & -- & -- & -- & -- & -- & 32.2 & 13.4 \\
Grounded-VideoLLM~\citep{wang2025GroundedVideoLLMSharpeningFinegrained} & Yes & \textbf{36.1} & \underline{46.2} & 30.3 & \underline{19.0} & 36.8 & 54.2 & 36.4 & \textbf{19.7} \\
VideoChat-TPO~\citep{yan2025TaskPreferenceOptimization} & Yes & -- & -- & -- & -- & 38.1 & 58.3 & 40.2 & 18.4 \\
\specialrule{\arrayrulewidth}{3pt}{5pt}
GRPO ($R_{\mathrm{acc}}$) & No & 31.6 & 42.8 & 28.9 & 17.3 & 42.1 & 67.8 & 40.5 & 16.7 \\
GRPO ($R_{\mathrm{acc}} + R_{\mathrm{nec}}$) & No & 33.1 & 45.0 & 30.2 & 18.1 & 42.8 & 69.1 & 41.2 & 17.2 \\
GRPO ($R_{\mathrm{acc}} + R_{\mathrm{suf}}$) & No & 33.6 & 45.7 & \underline{30.6} & 18.5 & \underline{43.5} & \underline{70.4} & \underline{42.9} & 17.7 \\
\method{} (Ours) & No & \underline{34.8} & \textbf{47.8} & \textbf{32.3} & \textbf{19.2} & \textbf{44.7} & \textbf{71.5} & \textbf{44.8} & \underline{18.8} \\
\hline
\end{tabular}
\end{table*}

\begin{table}[t]
\centering
\caption{General VideoQA on MVBench. Models are the same reward-ablation variants as Table~\ref{tab:nextgqa-grounded-qa}.}
\label{tab:mvbench}
\small
\begin{tabular}{lr}
\hline
Model & Acc \\
\specialrule{\arrayrulewidth}{0pt}{2pt}
Qwen3-VL-8B-Instruct & 61.1 \\
GRPO ($R_{\mathrm{acc}}$) & 62.0 \\
GRPO ($R_{\mathrm{acc}} + R_{\mathrm{suf}}$) & 62.3 \\
GRPO ($R_{\mathrm{acc}} + R_{\mathrm{nec}}$) & 61.8 \\
\method{} (Ours) & 62.1 \\
\hline
\end{tabular}
\end{table}

\subsection{Main results}

\paragraph{Counterfactual evidence rewards without temporal annotations improve temporal grounding.}
Although the policy receives no ground-truth temporal intervals during reinforcement training, the full reward improves localization across every benchmark.
On NExT-GQA (Table~\ref{tab:nextgqa-grounded-qa}), 
\method{} improves the joint grounded-QA metric Acc@IoU$\geq$0.5 from 12.6 to 20.2 over the base policy.
These gains extend to ReXTime (Table~\ref{tab:rextime}), where mIoU rises from 32.1 to 39.0 and Acc@IoU$\geq$0.5 from 24.8 to 32.0, demonstrating cross-dataset transfer within grounded VideoQA.
ActivityNet-TVG and Charades-STA (Table~\ref{tab:temporal-grounding}) test a further shift: they require localizing an interval from a language query rather than answering a multiple-choice question.
Despite being reinforcement-trained only on NExT-QA question--answer pairs, \method{} improves localization on both benchmarks without task-specific fine-tuning, demonstrating transfer across both datasets and tasks.
The full reward also outperforms the accuracy-only variant on grounding metrics, supporting the contribution of the counterfactual evidence rewards beyond reinforcement learning on answer correctness alone.

\paragraph{\method{} improves both grounding and answer accuracy over the base model.}
The improvements in localization do not come at the expense of answer quality.
Answer accuracy is preserved or slightly improved on NExT-GQA (Acc 70.0$\rightarrow$73.3) and ReXTime (74.1$\rightarrow$74.8), and general VideoQA on MVBench (Table~\ref{tab:mvbench}) rises from 61.1 to 62.1.
The model therefore becomes more evidence-faithful without the accuracy--grounding trade-off, and its general video-understanding ability is unaffected.

\paragraph{Sufficiency provides a stronger individual signal for temporal grounding than necessity.}
When added individually to the answer-correctness reward, $R_{\mathrm{suf}}$ yields higher mIoU than $R_{\mathrm{nec}}$ on all four grounding benchmarks: 31.1 versus 29.5 on NExT-GQA, 36.4 versus 35.6 on ReXTime, 33.6 versus 33.1 on ActivityNet-TVG, and 43.5 versus 42.8 on Charades-STA (Tables~\ref{tab:nextgqa-grounded-qa}--\ref{tab:temporal-grounding}).
These results align with the offline reward validation in Table~\ref{tab:reward-validation}, where sufficiency exhibits a larger effect size than necessity ($d=0.63$ versus $0.46$) and a higher proportion of positive gaps (72.2\% versus 62.8\%).
Combining both rewards further improves mIoU over either reward alone on all four benchmarks, demonstrating the benefit of jointly optimizing sufficiency and necessity.

\subsection{Sufficiency-necessity correlation analysis}

\begin{figure*}[ht]
    \centering
    \includegraphics[width=\textwidth]{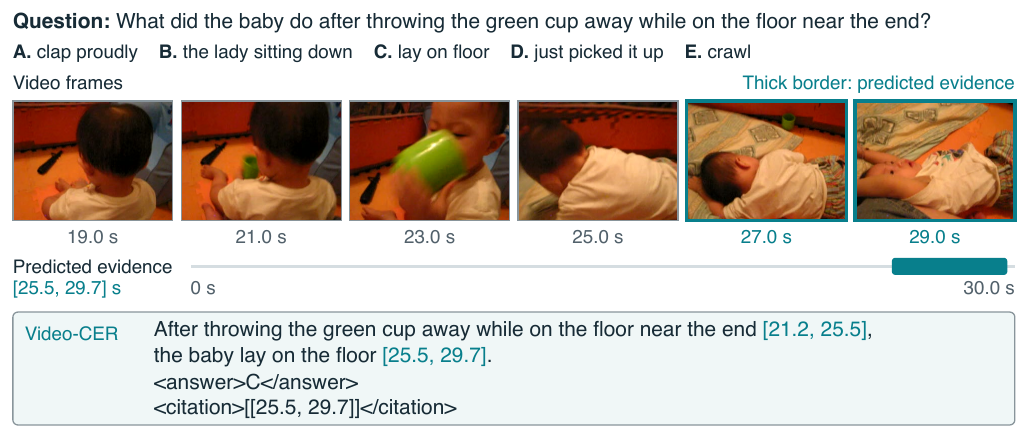}
    \caption{\textbf{Qualitative example on NExT-GQA.} Video frames and the verbatim model response with inline citations. Thick borders and the timeline mark the final predicted evidence interval.
    }
    \label{fig:qualitative}
\end{figure*}

To test whether the two signals are redundant, we correlate the random-corrected gaps defined in Section~\ref{sec:preliminaries}, which measure how much more strongly ground-truth evidence supports answerability than duration-matched random segments under each intervention.
Across NExT-GQA test samples, the sufficiency and necessity gaps are moderately positively correlated (Pearson $r=+0.52$; Spearman $\rho=+0.47$).
This association indicates that the two interventions capture related but non-identical evidence signals, motivating their joint use in the training reward.

\begin{figure}[htbp]
    \centering
    \includegraphics[width=\linewidth]{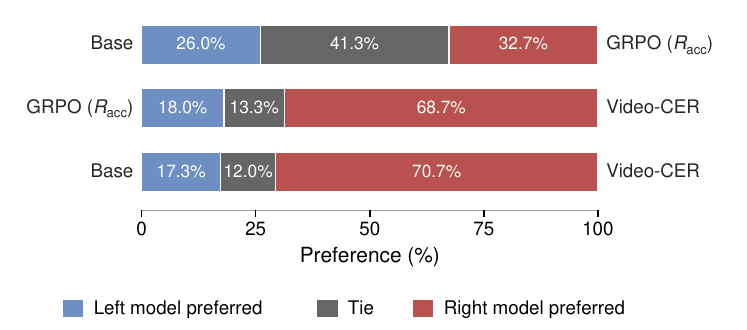}
    \caption{\textbf{Pairwise human preference.} Annotators compared responses from the base model, GRPO ($R_{\mathrm{acc}}$), and Video-CER, judging which better explains and localizes the answer. Each bar shows the percentages of 150 pairwise outcomes derived from the rankings (50 questions $\times$ three annotators) favoring the left model, tied, or favoring the right model.}
    \label{fig:pairwise-preference}
\end{figure}

\subsection{Visualization}

In Figure~\ref{fig:qualitative}, we illustrate how \method{} links its explanation to video moments through inline temporal citations.
The model correctly answers ``lay on floor'' and cites $[25.5, 29.7]$ seconds as supporting evidence.

\subsection{Human preference study}

Automatic temporal overlap metrics compare predicted spans against reference temporal annotations without considering whether the accompanying explanation matches the video.
To complement these metrics, we ask three annotators, including two authors and one non-author, 
to rank the responses of the base model, GRPO with accuracy reward only ($R_{\mathrm{acc}}$), and \method{} on 50 NExT-GQA test questions.
Each annotator ranks all 50 questions, yielding 150 rankings.
We sample only questions for which all three models select the correct answer option, holding answer correctness constant while evaluating the explanations and temporal citations.
For each question, each annotator sees the video, the question and its answer options, and the three responses, with model identities hidden and presentation positions balanced across questions.
Annotators rank the responses by how well the cited timestamps and the explanations are supported by what happens in the video.
Ties are allowed when responses are judged equally good.
We report the full protocol in the supplementary material.

\paragraph{Results.}
Figure~\ref{fig:pairwise-preference} shows the human pairwise preference outcomes.
Against GRPO ($R_{\mathrm{acc}}$), \method{} is preferred in 68.7\% of judgments and dispreferred in 18.0\%, with 13.3\% tied.
Against the base model, \method{} is preferred in 70.7\% of judgments and dispreferred in 17.3\%, with 12.0\% tied.
The accuracy-only baseline shows a smaller numerical advantage over the base model: 32.7\% preferred, 26.0\% dispreferred, and 41.3\% tied.
These results support the benefit of counterfactual evidence rewards beyond accuracy-only training.

\section{Conclusion}
\label{sec:conclusion}

We presented \method{}, an annotation-free reinforcement learning framework that learns temporal grounding for VideoQA without any ground-truth temporal intervals.
The key idea is to treat the policy's own temporal citations as proposed evidence and reward them through a counterfactual comparison: good evidence is \emph{sufficient}, so the cited segment alone provides enough visual information to determine the correct answer, and \emph{necessary}, so removing it makes the correct answer harder to determine from the remaining footage.
We use a frozen evidence scorer to turn these conditions into reward signals optimized with GRPO using only question--answer labels.
Across grounded VideoQA, temporal grounding, and general VideoQA benchmarks, \method{} improves localization without temporal supervision while preserving answer accuracy.
Our human preference study further shows that, on questions where all three models select the correct option, annotators rank \method{}'s explanations and cited
segments above both the base model and the accuracy-only ablation.
These results suggest that counterfactual evidence rewards are a scalable substitute for temporal annotations, pointing toward grounded video understanding that does not depend on costly interval labeling.


{
    \small
    \bibliographystyle{ieeenat_fullname}
    \bibliography{references}
}

\clearpage
\maketitlesupplementary
\providecommand{\mainpaperref}[1]{\ref*{#1}}

\appendix
\counterwithin{table}{section}
\counterwithin{figure}{section}
\counterwithin{equation}{section}
\renewcommand{\theequation}{\thesection\arabic{equation}}
\renewcommand{\thetable}{\thesection\arabic{table}}
\renewcommand{\thefigure}{\thesection\arabic{figure}}

\section{Training data}
\label{sec:supp-training-data}
When all responses to a question receive the same answer reward, that reward contributes no within-group advantage in GRPO.
DAPO filters out such groups during training~\citep{yu2026DAPOOpenSourceLLM}, and \citet{bae2026OnlineDifficultyFiltering} find that selecting questions of intermediate difficulty improves sample efficiency on math reasoning tasks.
Following this rationale, we retain questions that elicit both correct and incorrect answers in offline rollouts from the base model.
Even when every rollout gives the correct answer, the evidence rewards can still favor responses that cite better supporting evidence.
We therefore also retain questions in this group when the cited intervals vary substantially across rollouts.

For each of the 34,132 questions in the NExT-QA training set~\citep{xiao2021NExTQANextPhase}, we sample eight responses from Qwen3-VL-8B-Instruct~\citep{bai2025Qwen3VLTechnicalReport} at temperature 1.0.
We count a response as correct when its predicted answer letter matches the ground-truth label.
We exclude questions with zero correct responses and retain every question with one to seven correct responses.
For questions with eight correct responses, we measure how much the cited time intervals vary across responses.
We take the union of the cited intervals within each response and compute the mean temporal intersection-over-union (IoU) over all pairs of responses with nonempty unions.
We retain a question if the dispersion, defined as one minus this mean IoU, is at least 0.4.

\begin{table}[!hb]
    \centering
    \caption{Training questions grouped by the number of correct responses in the eight base-model rollouts used for selection.
    Percentages are relative to each column total.}
    \label{tab:supp-training-data}
    \small
    \begin{tabular}{lrr}
        \toprule
        Correct responses & Before filtering & After filtering \\
        \midrule
        0 of 8     & 3,456 (10.1\%)  & 0 (0.0\%) \\
        1--7 of 8  & 10,364 (30.4\%) & 10,364 (50.2\%) \\
        8 of 8     & 20,312 (59.5\%) & 10,272 (49.8\%) \\
        \midrule
        Total      & 34,132 & 20,636 \\
        \bottomrule
    \end{tabular}
\end{table}

Table~\ref{tab:supp-training-data} shows that filtering increases the fraction of questions with both correct and incorrect responses from 30.4\% to 50.2\%.
These percentages describe the offline selection rollouts.
During GRPO~\citep{shao2024DeepSeekMathPushingLimits}, the current policy generates fresh responses for each sampled prompt.
The 16K examples reported in Section~\mainpaperref{subsec:experiment-setup} of the main paper correspond to 16 prompts per step for 1,000 steps, drawn from the filtered pool of 20,636 questions.

\section{Training details}
\label{sec:supp-training}
\paragraph{Hyperparameters.}
The reward weights are $\lambda_{\mathrm{suf}}{=}0.2$ for sufficiency, $\lambda_{\mathrm{nec}}{=}0.2$ for necessity, $\lambda_{\mathrm{fmt}}{=}0.7$ for format, and $\lambda_{\mathrm{cov}}{=}0.5$ for the coverage penalty; scorer log-odds are clipped to $[-6,6]$.
Other hyperparameters can be found in Table~\ref{tab:hyperparameters}.

\paragraph{Choice of the clip range.}
Write $p = P_\phi(\mathrm{Yes}\mid Q,A_{1{:}K},V)$ for the scorer's answerability probability.
The scorer distribution is renormalized over the two label tokens, so $P_\phi(\mathrm{No}\mid Q,A_{1{:}K},V) = 1-p$ and the log-odds become
\begin{equation}
z \;=\; \mathrm{logit}(V) \;=\; \log \frac{p}{1-p}.
\end{equation}
Exponentiating and solving for $p$ inverts this map:
\begin{equation}
e^{z} = \frac{p}{1-p}
\;\Longleftrightarrow\;
p\,(1+e^{z}) = e^{z},
\end{equation}
\begin{equation}
p \;=\; \frac{e^{z}}{1+e^{z}} \;=\; \frac{1}{1+e^{-z}} \;=\; \sigma(z),
\end{equation}
so the log-odds and the sigmoid are inverse to each other, and a clip bound on $z$ is exactly a bound on $p$:
\begin{equation}
\sigma(-6) = \frac{1}{1+e^{6}} = \frac{1}{404.43} \approx 0.0025,
\end{equation}
\begin{equation}
\sigma(+6) = \frac{1}{1+e^{-6}} = 1-\sigma(-6) \approx 0.9975.
\end{equation}
The clip range $c{=}6$ was thus chosen because $z=-6$ and $z=+6$ correspond to probabilities of \textit{Yes} of roughly 0.25\% and 99.75\%, respectively.

Given this range, we set $\lambda_{\mathrm{suf}}{=}\lambda_{\mathrm{nec}}{=}0.2$ so that the counterfactual reward values are roughly of the same magnitude as the binary accuracy reward $R_{\mathrm{acc}} \in \{0,1\}$.

\begin{table}[h]
\centering
\caption{Training hyperparameters.}
\label{tab:hyperparameters}
\small
\begin{tabular}{ll}
\toprule
Hyperparameter & Value \\
\midrule
Base model             & Qwen3-VL-8B-Instruct~\citep{bai2025Qwen3VLTechnicalReport} \\
                       & Gemma-4-E4B-it~\citep{team2026Gemma4Technical} \\
Training method        & GRPO \\
Training epochs        & 1 \\
Learning rate          & $1.0 \times 10^{-6}$ \\
Random seed            & 1 \\
Effective batch size   & 16 \\
Rollouts per prompt    & 8 \\
Max prompt length      & 16,384 tokens \\
Max response length    & 2,048 tokens \\
KL coefficient         & 0.01 \\
Rollout temperature    & 1.0 \\
LR scheduler           & constant \\
Precision              & bfloat16 \\
Hardware               & 4 A800-SXM4 GPUs (80GB each) \\
\bottomrule
\end{tabular}
\end{table}

\paragraph{Computing environment.}
Training was conducted on four NVIDIA A800-SXM4 GPUs with 80GB of memory each, running Ubuntu 22.04.5 LTS.
Our environment used Python 3.11.15 and PyTorch 2.8.0.

\paragraph{Data preprocessing.}
Videos are sampled at 2 frames per second.
Each frame is resized so that its total pixel count is between 256 and 65,536.
The maximum prompt and response lengths are 16,384 and 2,048 tokens, respectively.

\section{Prompt templates}
We provide the complete prompt templates used by the policy and the frozen evidence scorer.
Placeholders in curly braces denote the video duration in seconds (to one decimal place), the question, the answer options, or the event description.

\subsection{Policy prompt}
The policy uses a user-only conversation with no system prompt.
We adapted the following template from the prompt in Zoom-Zero~\citep{shen2025ZoomZeroReinforcedCoarsetoFine} and use it for Qwen GRPO training and evaluation on NExT-GQA~\citep{xiao2024CanTrustYour} and ReXTime~\citep{chen2024ReXTimeBenchmarkSuite}.

\begin{titledpromptbox}{Policy -- User Prompt}
<video>\par
This video in total has \{duration\} seconds.
Answer the question according to the content of the video.\par
\medskip
\{question\}\par
A. \{option A\}\par
B. \{option B\}\par
C. \{option C\}\par
D. \{option D\}\par
E. \{option E\}\par
\medskip
Identify the key visual content relevant to the given question and options, marking precise time ranges in seconds, and present them in an interleaved analysis format.
For example: "After folding the face towel [5.2, 10.4], the person placed it on the bed [20.3, 30.8]."\par
Then, provide your answer within the <answer> </answer> tags, output the corresponding letter of the option.
At the same time, in the <citation> </citation> tags, include only the precise video segments (in seconds) that strongly support your answer, in the format of [[s1, e1], [s2, e2], ...].
Do not list unrelated time ranges.
For example: <answer>A</answer>\par
<citation>[[20.3, 30.8]]</citation>.
\end{titledpromptbox}

\subsection{Temporal grounding prompt}
For ActivityNet-TVG~\citep{krishna2017DenseCaptioningEventsVideos} and Charades-STA~\citep{gao2017TALLTemporalActivity}, we adapted the following template from the prompt in VideoAuto-R1~\citep{liu2026VideoAutoR1VideoAuto}.
We replace \texttt{\{caption\}} with the benchmark's event description.

\begin{titledpromptbox}{Temporal Grounding -- User Prompt}
<video>\par
Locate the start and end timestamps of the video segment corresponding to the description: \{caption\}
Please provide the start and end timestamps (in seconds, precise to one decimal places) in the format [start, end].
\end{titledpromptbox}

\subsection{Evidence scorer prompt}
The frozen evidence scorer receives either the cited-only clip for sufficiency or the residual clip for necessity, together with the original question and options.
The active training prompt uses the evidence variant below and does not include a system prompt.

\begin{titledpromptbox}{Evidence Scorer -- User Prompt}
<video>\par
\{question\}\par
A. \{option A\}\par
B. \{option B\}\par
C. \{option C\}\par
D. \{option D\}\par
E. \{option E\}\par
\medskip
Does the video provide enough evidence to determine the correct answer to the question?
Respond with exactly one line in the format "Answer: Yes" or "Answer: No".
\end{titledpromptbox}

At scoring time, we append the cue \texttt{Answer:} after the chat template and read the logits of the next-token labels \texttt{Yes} and \texttt{No}.
The evidence score is computed from their logit difference.

\section{Evidence reward sensitivity}
\label{sec:supp-boundary-sensitivity}
The random-segment control in the main paper compares the scorer's response to the annotated evidence with its response to a randomly sampled segment of the same duration.
Here we test how the reward changes when we systematically vary the position or duration of the annotated interval.
We sample 1,000 NExT-GQA questions with a single annotated interval $G$.
For each question, we construct candidate intervals $P$ at temporal IoU $0.3$, $0.5$, and $0.7$ with $G$.

\begin{table}[!b]
\centering
\caption{Mean evidence reward difference between modified and original intervals at each IoU.}
\label{tab:supp-boundary-sensitivity}
\small
\begin{tabular}{@{}lrrr@{}}
\toprule
 & IoU $0.3$ & IoU $0.5$ & IoU $0.7$ \\
\midrule
Shift    & $-0.159$ & $-0.080$ & $-0.034$ \\
Expand   & $+0.445$ & $+0.255$ & $+0.148$ \\
Contract & $-0.372$ & $-0.273$ & $-0.161$ \\
\bottomrule
\end{tabular}
\end{table}

We use the frozen Qwen3-VL-8B-Instruct scorer and the training reward weights.
For the citation set $S=\{P\}$, the scorer evaluates $V_{\mathrm{cited}}$ for sufficiency and $V_{\setminus\mathrm{cited}}$ for necessity.
For the reference $S=\{G\}$, the corresponding clips are $V_{\mathrm{gt}}$, which retains the annotated interval, and $V_{\setminus\mathrm{gt}}$, which removes it.
For each question, we compute $\Delta R$ by subtracting the evidence reward for the annotated interval $G$ from the reward for the modified interval $P$.
\begin{equation}
\begin{aligned}
\Delta R
&= \lambda_{\mathrm{suf}}\bigl[R_{\mathrm{suf}}(P) - R_{\mathrm{suf}}(G)\bigr] \\
&\quad + \lambda_{\mathrm{nec}}\bigl[R_{\mathrm{nec}}(P) - R_{\mathrm{nec}}(G)\bigr],
\end{aligned}
\end{equation}
where $\lambda_{\mathrm{suf}}=\lambda_{\mathrm{nec}}=0.2$ as in Eq.~(\mainpaperref{eq:full-reward}).
We exclude intervals outside the video.
At each IoU, we average the reward differences across valid shift directions for each question.
We compute 95\% confidence intervals from 5,000 bootstrap samples of videos.

Table~\ref{tab:supp-boundary-sensitivity} reports the mean differences using all valid pairs at each IoU.
The shaded bands in the figures show 95\% confidence intervals.

\subsection{Shift}
We shift the annotated interval $G$ left or right while keeping its duration fixed.
Figure~\ref{fig:supp-boundary-shift} shows that the mean reward falls as the shift moves the interval farther from the annotated event.
Relative to $G$, the mean reward drops by $0.034$ at IoU $0.7$, by $0.080$ at IoU $0.5$, and by $0.159$ at IoU $0.3$.
This pattern shows that the reward is sensitive to where the interval is placed, even when its duration stays the same.

\noindent\begin{minipage}{\columnwidth}
\centering
\includegraphics[width=.95\linewidth]{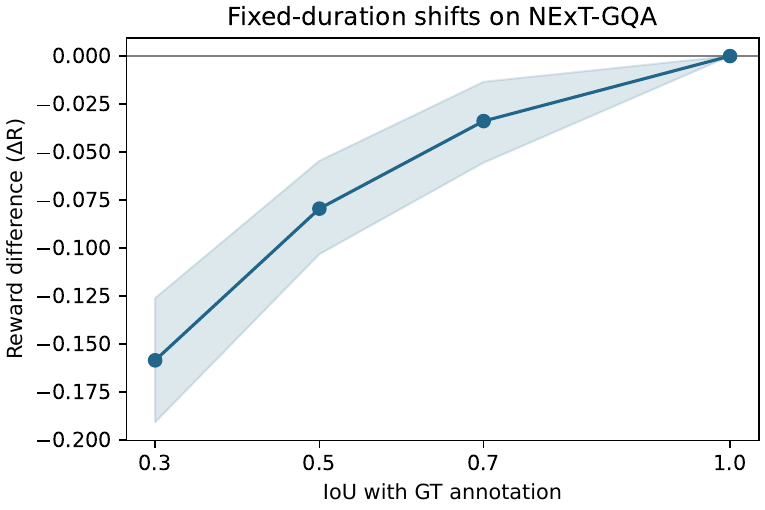}
\captionof{figure}{Mean change in evidence reward after shifting the annotated interval left or right at fixed duration.
The shaded band shows the 95\% confidence interval at each temporal IoU.}
\label{fig:supp-boundary-shift}
\end{minipage}

\subsection{Expansion}
We extend the annotated interval $G$ equally at both ends so that every candidate contains the full annotation.
Relative to $G$, the mean evidence reward increases by $0.148$ at IoU $0.7$, by $0.255$ at IoU $0.5$, and by $0.445$ at IoU $0.3$ (Fig.~\ref{fig:supp-boundary-expand}).
The evidence reward alone thus favors longer citations even when they already contain all the annotated evidence.
This motivates the coverage penalty, which discourages citations from including extra footage that may be irrelevant to the answer.

\noindent\begin{minipage}{\columnwidth}
\centering
\includegraphics[width=.95\linewidth]{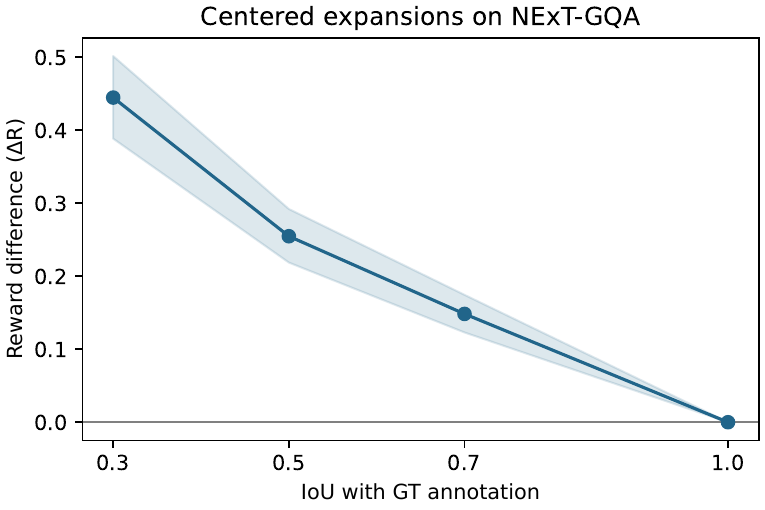}
\captionof{figure}{Mean change in evidence reward after extending the annotated interval equally at both ends.
The shaded band shows the 95\% confidence interval at each temporal IoU.}
\label{fig:supp-boundary-expand}
\end{minipage}

\subsection{Contraction}
We trim the annotated interval $G$ equally at both ends so that each candidate retains its center.
Relative to $G$, the mean evidence reward decreases by $0.161$ at IoU $0.7$, by $0.273$ at IoU $0.5$, and by $0.372$ at IoU $0.3$ (Fig.~\ref{fig:supp-boundary-contract}).
The more annotated content we remove, the larger the mean reward loss.
The evidence reward therefore discourages citations that cover too little of the annotated event.

\vspace{\baselineskip}
\noindent\begin{minipage}{\columnwidth}
\centering
\includegraphics[width=.95\linewidth]{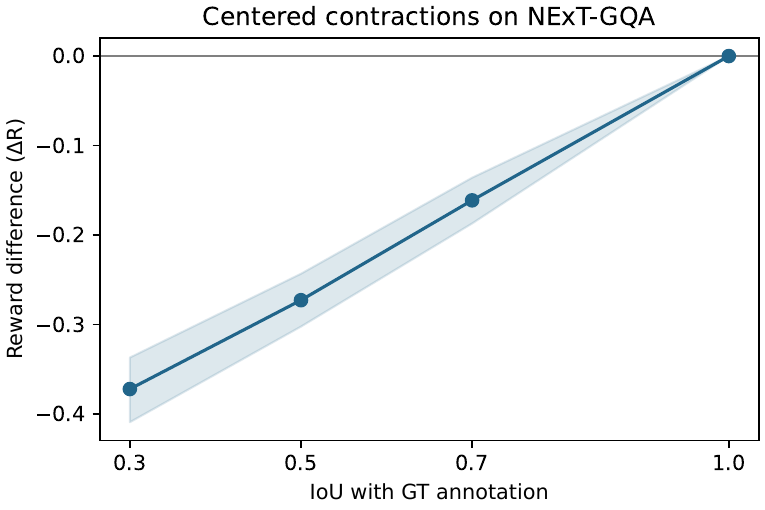}
\captionof{figure}{Mean change in evidence reward after trimming the annotated interval equally at both ends.
The shaded band shows the 95\% confidence interval at each temporal IoU.}
\label{fig:supp-boundary-contract}
\end{minipage}

\section{\method{} with Gemma-4-E4B-it}
\label{sec:supp-gemma}
To test whether the grounding gains observed with Qwen3-VL-8B-Instruct extend to a second architecture, we apply \method{} to Gemma-4-E4B-it~\citep{team2026Gemma4Technical}.
Given the available compute, we compare the base model with the policy after 400 GRPO steps on NExT-GQA and ReXTime (Tables~\ref{tab:supp-gemma-nextgqa} and~\ref{tab:supp-gemma-rextime}).

\begin{table}[ht]
\centering
\caption{Gemma-4-E4B-it results on NExT-GQA.}
\label{tab:supp-gemma-nextgqa}
\small
\setlength{\tabcolsep}{2.3pt}
\begin{tabular*}{\columnwidth}{@{\extracolsep{\fill}}lccccc@{}}
\toprule
Model & mIoU & \shortstack{R@1\\(IoU$\geq$0.3)} & \shortstack{R@1\\(IoU$\geq$0.5)} & Acc & \shortstack{Acc@IoU\\$\geq$0.5} \\
\midrule
Base & 21.32 & 28.45 & 15.14 & 59.18 & 9.80 \\
\method{} & 25.08 & 34.04 & 18.48 & 61.53 & 12.46 \\
\bottomrule
\end{tabular*}
\end{table}

\begin{table}[ht]
\centering
\caption{Gemma-4-E4B-it results on ReXTime.}
\label{tab:supp-gemma-rextime}
\small
\setlength{\tabcolsep}{2.3pt}
\begin{tabular*}{\columnwidth}{@{\extracolsep{\fill}}lccccc@{}}
\toprule
Model & mIoU & \shortstack{R@1\\(IoU$\geq$0.3)} & \shortstack{R@1\\(IoU$\geq$0.5)} & Acc & \shortstack{Acc@IoU\\$\geq$0.5} \\
\midrule
Base & 17.96 & 22.58 & 15.96 & 64.39 & 11.40 \\
\method{} & 22.88 & 31.16 & 18.46 & 65.36 & 13.36 \\
\bottomrule
\end{tabular*}
\end{table}

With \method{}, the fraction of questions for which Gemma both answers correctly and localizes the supporting evidence rises from 9.80\% to 12.46\% on NExT-GQA and from 11.40\% to 13.36\% on ReXTime.
Answer accuracy and mIoU also increase on both datasets.

\section{Human preference study}
\label{App:human study}

This study tests whether the gains on automatic localization metrics correspond to an improvement that humans can recognize in the model's written reasoning and citations.
We ask annotators to watch the full video and read each model's complete response, including the intermediate explanation and its inline timestamps.
They judge the faithfulness of each model's reasoning to the video by checking whether its explanation accurately describes the cited moments and whether the final citations support its answer.

\begin{figure*}[p]
\centering
\includegraphics[width=\textwidth]{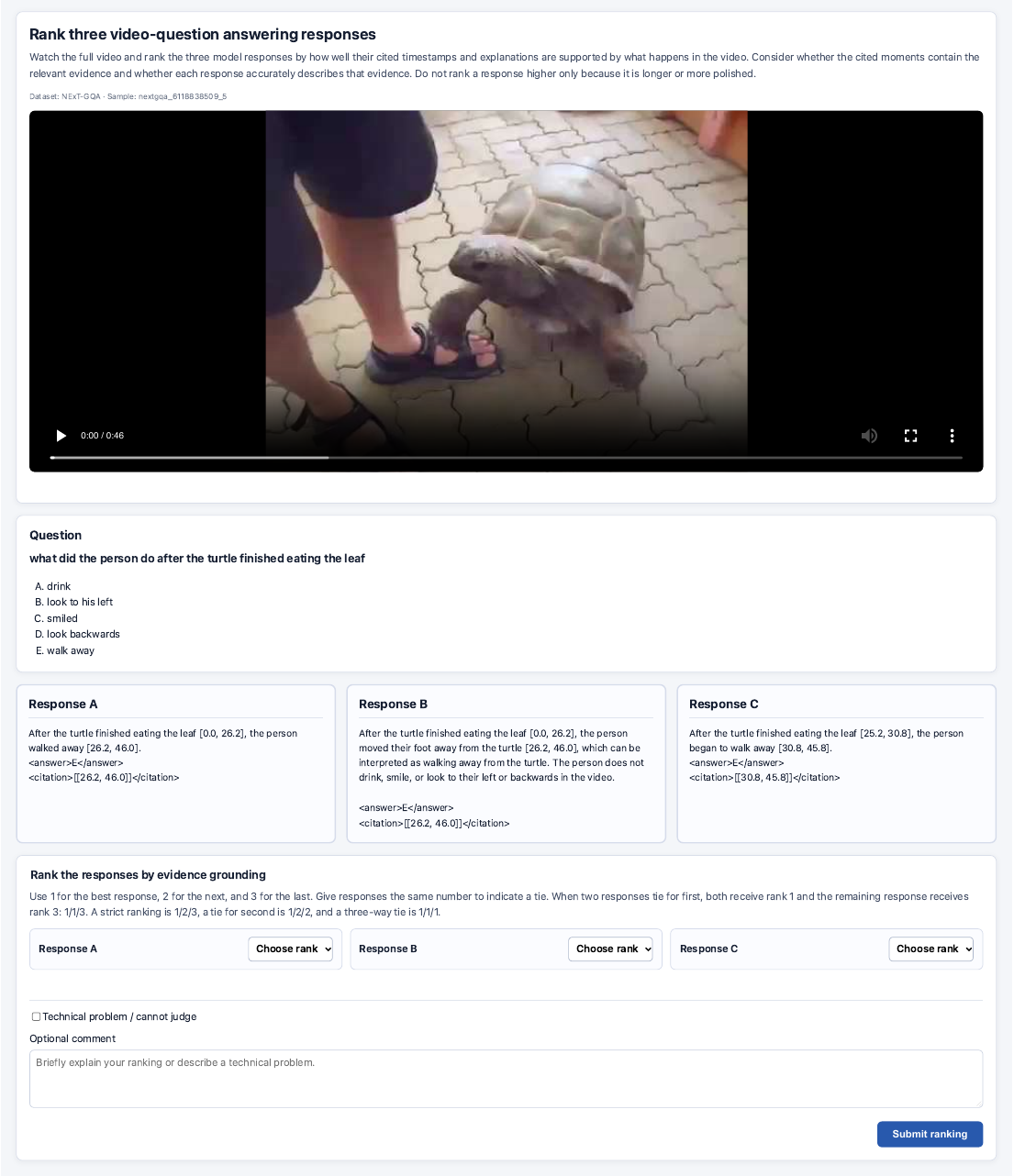}
\caption{Annotation interface for the human preference study.
Annotators watch the video, review the question and three anonymized model responses, and assign competition ranks based on evidence grounding; ties are allowed.}
\label{fig:interface}
\end{figure*}

\paragraph{Protocol.}
We sample 50 questions from the NExT-GQA test split for which the base model, GRPO ($R_{\mathrm{acc}}$), and \method{} all select the correct answer option, produce valid span predictions, and give pairwise-distinct responses.
Three annotators, including both authors and non-authors, each rank the three responses on all 50 questions, yielding 150 rankings.
All three annotators gave informed consent to participate in the preference study.
For each question, annotators see the video, question, answer options, and three responses, with model identities hidden and presentation positions balanced across questions.
Annotators judge how well the cited timestamps and explanations are supported by the video, using standard competition ranking (1 = best; ties allowed, so the admissible patterns are $(1,2,3)$, $(1,1,3)$, $(1,2,2)$ and $(1,1,1)$).
Pairwise outcomes are derived from the rankings: for a pair $(i,j)$, $i$ wins if it receives the strictly smaller rank.
Figure~\ref{fig:interface} shows the annotation interface used in the study.

\paragraph{Validity checks.}
All 150 rankings follow an admissible pattern.
Each model appears in each display position on 16 or 17 questions.
Mean ranks for positions A, B, and C are 1.85, 1.69, and 1.79, respectively.
A Friedman test~\citep{friedman1937UseRanksAvoid} comparing the three positions within each question, after averaging ranks across annotators, detects no position effect ($\chi^2(2)=1.88$, $p=0.39$).

\paragraph{Rank distribution.}
Annotators assign \method{} rank~1 in 117 of 150 rankings (78.0\%), compared with 26.0\% for GRPO ($R_{\mathrm{acc}}$) and 24.7\% for the base model (Table~\ref{tab:human-rank-distribution}).

\begin{table}[ht]
\centering
\caption{Distribution of the 150 ranks assigned to each model.}
\label{tab:human-rank-distribution}
\small
\begin{tabular}{lrrr}
\toprule
Model & Rank 1 & Rank 2 & Rank 3 \\
\midrule
Base & 24.7\% & 47.3\% & 28.0\% \\
GRPO ($R_{\mathrm{acc}}$) & 26.0\% & 53.3\% & 20.7\% \\
\method{} & \textbf{78.0\%} & 8.7\% & 13.3\% \\
\bottomrule
\end{tabular}
\end{table}

\paragraph{Pairwise outcomes.}
In both pairwise comparisons, each annotator records more wins than losses for \method{} on explanation and citation quality.
Across annotators, \method{} wins 70.7\% of comparisons against the base model and 68.7\% against GRPO ($R_{\mathrm{acc}}$) (Table~\ref{tab:human-pairwise-outcomes}).

\begin{table}[h]
\centering
\caption{Pairwise human preference over 150 rankings from three annotators on 50 questions.}
\label{tab:human-pairwise-outcomes}
\small
\begin{tabular}{lrrr}
\toprule
Pair ($i$ vs.\ $j$) & $i$ wins & Ties & $j$ wins \\
\midrule
Base vs.\ GRPO ($R_{\mathrm{acc}}$) & 26.0\% & 41.3\% & 32.7\% \\
Base vs.\ Ours     & 17.3\% & 12.0\% & 70.7\% \\
GRPO ($R_{\mathrm{acc}}$) vs.\ Ours & 18.0\% & 13.3\% & 68.7\% \\
\bottomrule
\end{tabular}
\end{table}

For each model pair, we count one outcome per question.
The model receiving more strict preferences from the three annotators wins the question.
Equal counts yield a tie.
We apply a two-sided exact sign test~\citep{dixon1946StatisticalSignTest} to the decisive questions.
\method{} wins 38 questions and loses 6 against the base model (6 ties, $p<0.00001$).
Against GRPO ($R_{\mathrm{acc}}$), it wins 39 and loses 7 (4 ties, $p<0.00001$).
GRPO ($R_{\mathrm{acc}}$) and the base model split the decisive questions 20 to 18 (12 ties, $p=0.87$).

\paragraph{Preferences by annotator group.}
Against the base model, 66\% of judgments from authors and 80\% from non-authors favored \method{}.
Against accuracy-only GRPO, the corresponding rates were 65\% and 76\%.
Non-authors thus preferred \method{} more often than authors did, by 14 percentage points against the base model and 11 percentage points against accuracy-only GRPO.

\paragraph{Inter-annotator agreement.}
We assess inter-annotator agreement on which response provides better explanations and temporal citations.
When both annotators express a strict preference, they favor the same response in 73.8\% of comparisons between \method{} and the base model (90/122) and 75.4\% of comparisons between \method{} and accuracy-only GRPO (89/118).
These shared preferences overwhelmingly favor \method{}: both annotators select it in 82 of the 90 agreements against the base model (91.1\%) and 78 of the 89 against accuracy-only GRPO (87.6\%).

\end{document}